\documentclass[10pt,twocolumn,letterpaper]{article}

\usepackage{wacv}      
\usepackage{comment}
\usepackage{stfloats}
\usepackage{array}

\definecolor{wacvblue}{rgb}{0.21,0.49,0.74}
\usepackage[pagebackref,breaklinks,colorlinks,allcolors=wacvblue]{hyperref}

\usepackage{booktabs}
\usepackage{amssymb}
\usepackage{graphicx}
\usepackage{cuted}
\usepackage{capt-of}

\def\wacvPaperID{1196} 
\def\confName{WACV}
\def\confYear{2027}

\title{AgroMap3D: Reliability-Aware Dense Mapping from Agricultural UAV Video}

\author{
Javed Ahmad \quad
Shafiq Ahmad \quad
Dario Amiri \quad
Fiora Pirri\\
DeepPlants, Rome, Italy\\
{\small\texttt{\{javed, shafiq, dario, fiora\}@deepplants.com}}
}

\begin{document}
\maketitle

\AddToHookNext{shipout/foreground}{%
  \put(0,-\dimexpr\paperheight-0.4in\relax){%
    \makebox[\paperwidth][c]{\parbox[b]{\textwidth}{%
      \fontsize{7}{8}\selectfont\raggedright
      \textbf{Accepted at WACV 2027.} \textcopyright{} 2027 IEEE.
      Personal use of this material is permitted. Permission from IEEE must be
      obtained for all other uses, in any current or future media, including
      reprinting/republishing this material for advertising or promotional
      purposes, creating new collective works, for resale or redistribution
      to servers or lists, or reuse of any copyrighted component of this
      work in other works.}}}}

\begin{strip}
  \centering
  \includegraphics[
    width=0.97\textwidth,
    trim=0 120 0 75,
    clip
  ]{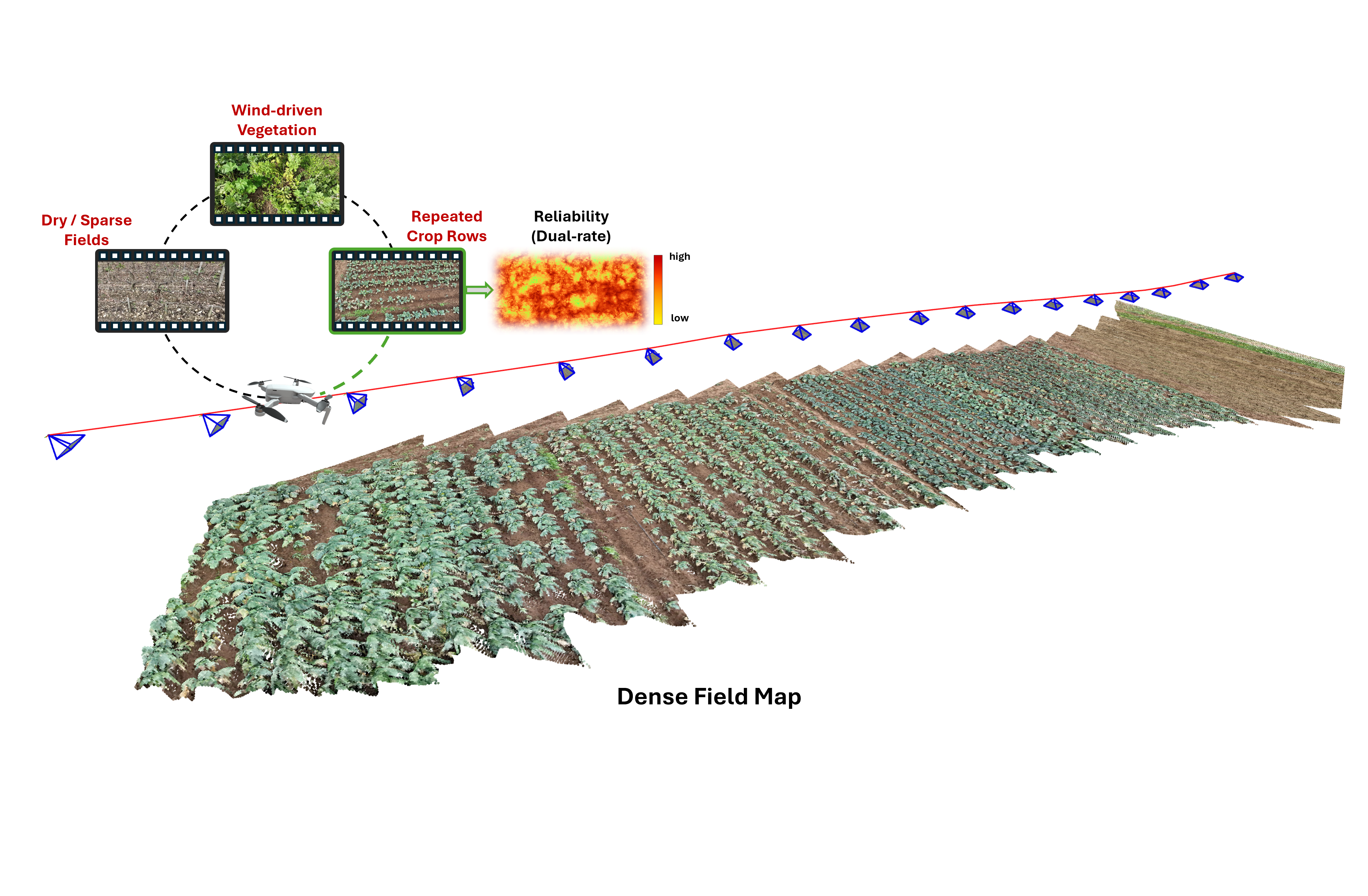}

\captionof{figure}{
AgroMap3D performs dense agricultural UAV mapping in scenes with
wind-driven vegetation, repetitive crop rows, and weak texture.
It combines local feed-forward geometry, dual-rate reliability
weighting, and an optional uncertain global pose cue to refine
camera poses and assemble a dense field map while retaining
vegetation geometry.
}
\label{fig:intro_teaser}
\end{strip}    
\begin{abstract}
Dense 3D mapping from agricultural UAV video is difficult due to repetitive
crop structure, weak texture, thin vegetation, and wind-driven motion, which
can make visual constraints ambiguous or temporally inconsistent. We present
\textbf{AgroMap3D}, a reliability-aware framework that uses feed-forward 3D
geometry as a local provider and reconciles relative constraints through
pose-graph optimization. A dual-rate reliability mechanism evaluates
stability on keyframe pairs and a denser temporal stream, down-weighting
unreliable pose constraints while retaining vegetation geometry. When
available, an uncertain global pose cue provides metric and field-scale
context, and the refined poses assemble the local geometry into a dense map.
We evaluate on our AgroMap3D dataset, comprising 22 agricultural UAV
sequences, and on the public GrapeSLAM dataset using synthetically degraded
global pose cues derived from trajectory references. Ablations on the
AgroMap3D dataset show that local geometry reduces mean aligned trajectory
error relative to the degraded cue, while reliability weighting further
reduces mean absolute trajectory error relative to provider confidence alone.
Qualitative reconstructions illustrate the effect of pose refinement on
dense-map assembly. Further project details and resources are available at
\url{https://deepplants.github.io/agromap3d/}.
\end{abstract}
\vspace{-0.3cm}
\section{Introduction}
\label{sec:intro}

Dense 3D reconstruction from agricultural UAV video supports crop monitoring, phenotyping, growth analysis, and other spatial applications. Although UAVs efficiently cover large areas using lightweight RGB cameras, recovering geometrically consistent 3D structure remains difficult.

Agricultural scenes combine repetitive crop rows, weakly textured soil and dry vegetation, thin structures, and non-rigid wind-driven motion. These effects can corrupt correspondences during long flights, viewpoint changes, turns, and revisits. Unlike many dynamic-scene settings, however, moving vegetation cannot simply be removed because it is itself part of the desired map.

Recent feed-forward 3D models such as DUSt3R~\cite{wang2024dust3r}, MASt3R~\cite{leroy2024grounding}, MUSt3R~\cite{cabon2025must3r}, and VGGT~\cite{wang2025vggt} recover dense geometry or camera information directly from RGB observations, and have enabled systems such as MASt3R-SLAM~\cite{murai2025mast3r} and VGGT-SLAM~\cite{maggio2026vggt}. However, strong local predictions do not necessarily produce a coherent field-scale reconstruction: unreliable constraints in repetitive or non-rigid regions can accumulate into long-range drift. Conversely, an uncertain global pose cue can provide useful metric and field-scale context but should not be treated as exact camera motion.

We introduce \textbf{AgroMap3D}, a reliability-aware dense mapping framework that uses a feed-forward model as a \emph{local geometric provider}. Consecutive keyframes provide relative constraints and dense 3D measurements, while a dual-rate reliability mechanism evaluates stability on both keyframe pairs and a denser temporal stream. Unreliable constraints are down-weighted without removing vegetation geometry from the reconstruction. When available, an uncertain global pose cue provides metric scale and motion context and enters pose-graph optimization as a soft $SE(3)$ factor. The refined poses assemble the local predictions into a dense field map. Figure~\ref{fig:intro_teaser} illustrates the setting and reconstruction.

We evaluate the proposed method on our AgroMap3D dataset and also on the public GrapeSLAM dataset~\cite{wang2025grapeslam}, using synthetically degraded global pose cues derived from trajectory references. Controlled ablations on the AgroMap3D dataset examine global anchoring, local visual refinement, and the added benefit of combined reliability weighting over provider confidence. The RGB-only SLAM baselines are complete systems that receive no pose cue, so these comparisons reflect different input configurations. Validation with independently measured onboard cues remains future work. The supplementary material provides dense-map comparisons and failure cases. These maps illustrate field-scale alignment and spatial coherence qualitatively; quantitative surface-accuracy benchmarking is limited by the absence of an independent dense geometric reference.

\noindent Our main contributions are:
\begin{itemize}
    \item A reliability-aware agricultural UAV mapping formulation using local geometry from feed-forward 3D models to handle repetitive structure, weak texture, and non-rigid vegetation.

    \item A dual-rate reliability framework for pose-graph optimization that reweights visual constraints beyond provider confidence using keyframe and intermediate-frame evidence while retaining vegetation geometry.

    \item An evaluation on the AgroMap3D and GrapeSLAM datasets against RGB-only learned SLAM systems, complemented by controlled reliability and global-cue ablations and qualitative dense-map analysis on the AgroMap3D dataset.
\end{itemize}
\section{Related Work}
\label{sec:related_work}

\paragraph{Classical and learned visual mapping.}
Classical SfM and feature-based SLAM recover camera motion and 3D structure
by matching visual observations across views and enforcing geometric
consistency through optimization
~\cite{campos2021orb,schonberger2016structure,pan2024global}.
Learning-based visual odometry and SLAM systems such as
DROID-SLAM~\cite{teed2021droid} and Deep Patch Visual
Odometry~\cite{teed2023deep} replace or augment hand-crafted components
with learned correspondence and update mechanisms, but still depend on
sufficiently reliable visual evidence. In agricultural UAV imagery,
repetitive crop structure, weak texture, and non-rigid vegetation can make
such evidence ambiguous. External positioning can provide useful
metric-scale and global motion information, but noisy measurements should
be treated as uncertain cues rather than exact camera motion. AgroMap3D
addresses this setting by combining local visual geometry with an optional
uncertain global pose cue.
\vspace{-5mm}
\paragraph{Feed-forward geometric reconstruction.}
Recent feed-forward models recover dense 3D geometry directly from RGB
images, reducing reliance on conventional feature matching and
triangulation~\cite{wang2024dust3r,leroy2024grounding,
cabon2025must3r,wang2025vggt}. DUSt3R~\cite{wang2024dust3r} and
MASt3R~\cite{leroy2024grounding} provide strong pairwise geometry and
correspondences, while MUSt3R~\cite{cabon2025must3r} and
VGGT~\cite{wang2025vggt} extend learned geometric prediction to multi-view
settings. Fast3R~\cite{yang2025fast3r}, Pow3R~\cite{jang2025pow3r}, and
MASt3R-SfM~\cite{duisterhof2025mast3r} further study larger image
collections, geometric priors, and integration with reconstruction
pipelines. Although these models provide strong local geometric
measurements, their predictions alone do not guarantee globally coherent
reconstruction over long and visually ambiguous sequences. AgroMap3D
therefore uses feed-forward geometry as a \emph{local measurement provider}
whose constraints are reliability-weighted before global reconciliation.
\vspace{-5mm}
\paragraph{Long-sequence reconstruction and learned SLAM.}
Recent methods combine learned geometric priors with mechanisms for
long-sequence processing. MASt3R-SLAM~\cite{murai2025mast3r} and
VGGT-SLAM~\cite{maggio2026vggt} integrate learned geometry into SLAM-style
tracking and global optimization. VGGT-Long~\cite{deng2025vggt} and
S-MUSt3R~\cite{antsfeld2026s} process long sequences through overlapping
segments and global alignment, while CUT3R~\cite{wang2025continuous} and
Point3R~\cite{wu2026point3r} propagate information through recurrent or
spatial memory. {R}$^3$~\cite{xu2026r} uses confidence-weighted relative pose
prediction followed by global trajectory aggregation. AgroMap3D builds on this line of work for agricultural UAV video. There, repetitive vegetation and wind-driven motion can make local constraints very uneven in reliability, and an uncertain global pose cue can add metric-scale and field-scale information.
\vspace{-5mm}
\paragraph{Reliability and dynamic-scene reconstruction.}
Dynamic content violates the rigid-scene assumptions underlying many
visual mapping systems. DynaSLAM~\cite{bescos2018dynaslam} removes regions
associated with moving objects to preserve a static map, while
MonST3R~\cite{zhang2025monst3r} explicitly models time-varying scene
geometry. ViPE~\cite{huang2025vipe} combines motion-aware masking and
confidence-weighted visual constraints for robust camera estimation, and
DROID-W~\cite{li2026droidw} estimates uncertainty from multi-view feature
inconsistency to down-weight unreliable residuals during optimization.
AgroMap3D similarly exploits reliability-aware optimization, but addresses
a different requirement: vegetation may be unreliable for localization
while remaining essential scene content for dense agricultural
reconstruction. We therefore reduce the influence of unstable visual
constraints during pose estimation rather than discarding the
corresponding vegetation from the final map.
\vspace{-5mm}
\paragraph{Agricultural mapping and datasets.}
Agricultural mapping datasets span different platforms, environments, and
sensor configurations. GrapeSLAM~\cite{wang2025grapeslam} provides UAV
vineyard sequences with RTK/IMU trajectories, while
AgriLiRa4D~\cite{zhan2025agrilira4d} provides multi-sensor UAV data with
high-accuracy trajectory references. Rosario~\cite{pire2019rosario} and the
Under-Canopy dataset~\cite{cuaran2024under} instead focus on ground-robot
operation in agricultural environments. 
We evaluate reliability-aware dense mapping on the AgroMap3D and GrapeSLAM datasets.
\section{Method}
\label{sec:proposed_pipeline}

AgroMap3D converts local feed-forward geometry into a dense field
representation. Given monocular UAV video and, when available, a noisy
global pose prior, it estimates local geometry between keyframes, evaluates
temporal reliability on a denser frame stream, jointly reconciles the
resulting constraints through pose-graph optimization, and assembles the
local geometry using the refined camera poses.

\subsection{Problem Formulation and Local Geometry}
\label{subsec:overview}

Let $\mathcal{I}=\{I_t\}_{t=1}^{T}$ denote the RGB video and
$\mathcal{K}=\{k_1,\ldots,k_N\}$ the selected keyframes. We estimate a
camera-to-world pose $\mathbf{T}_k\in SE(3)$ for every
$k\in\mathcal{K}$. When available, a noisy pose
$\mathbf{T}^{\mathrm{prior}}_k\in SE(3)$ provides an uncertain global cue.
For brevity, $I_i$ and $\mathbf{T}_i$ denote the image
$I_{k_i}$ and pose $\mathbf{T}_{k_i}$ of the $i$th selected keyframe.

Rather than using a feed-forward model as a complete long-sequence SLAM
system, AgroMap3D uses it as a \emph{local geometric provider} $\Phi$.
We instantiate $\Phi$ with the released MASt3R ViT-Large metric
model~\cite{leroy2024grounding} and apply it to neighboring keyframe pairs
$(I_i,I_j)$. The provider predicts dense pointmaps together with pixel-wise
geometric confidence. Correspondences are filtered and weighted using this
confidence and robustly aligned through weighted 3D--3D alignment to obtain
a relative-pose estimate
\begin{equation}
\widetilde{\mathbf{Z}}_{ij}
\approx
\mathbf{T}_{i}^{-1}\mathbf{T}_{j}.
\label{eq:relative_pose}
\end{equation}

Specifically, the local pointmaps are aligned using weighted
$\mathrm{Sim}(3)$ estimation with outlier rejection, yielding rotation
$\widetilde{\mathbf{R}}_{ij}$ and translation
$\widetilde{\mathbf{t}}_{ij}$. When a pose prior is available, its
translation baseline is used to establish the metric magnitude of the
visual translation:
\begin{equation}
s_{ij}
=
\frac{
\left\|
\mathbf{t}^{\mathrm{prior}}_{j}
-
\mathbf{t}^{\mathrm{prior}}_{i}
\right\|_2
}{
\left\|
\widetilde{\mathbf{t}}_{ij}
\right\|_2
},
\qquad
\mathbf{t}_{ij}
=
s_{ij}\widetilde{\mathbf{t}}_{ij}.
\label{eq:metric_scale}
\end{equation}

The resulting relative-pose measurement
$\mathbf{Z}_{ij}\in \mathrm{SE}(3)$ retains the visual rotation
$\widetilde{\mathbf{R}}_{ij}$ and translation direction, while its
translation magnitude is set by the pose-prior baseline. The same scale
factor is applied to the corresponding local 3D points. When no prior is
available, this metric rescaling is omitted.

The MASt3R pixel-wise confidence is also summarized at the constraint
level. We represent the base visual-edge weighting as
\begin{equation}
\mathbf{\Omega}^{\Phi}_{ij}
=
\operatorname{diag}
\left(
\omega^{r,\Phi}_{ij}\mathbf{I}_3,\,
\omega^{t,\Phi}_{ij}\mathbf{I}_3
\right),
\label{eq:base_information}
\end{equation}
where the rotational and translational weights are derived from the mean
confidence of the retained correspondences and their geometric support.
These are confidence-derived pose-factor weights rather than calibrated
inverse-covariance estimates. Thus, the provider confidence contributes
at the constraint level instead of being interpreted pixel-by-pixel as
a $6\times6$ information matrix.

Subsampled local points from the same MASt3R predictions are retained for
dense reconstruction after pose refinement. Local geometry estimation
requires sufficient visual overlap. The reported graph connects consecutive
keyframes only and includes no explicit long-range loop-closure factors;
intermediate video frames are used by the reliability mechanism described
next.

\begin{figure}[t]
    \centering
    \includegraphics[width=\linewidth]{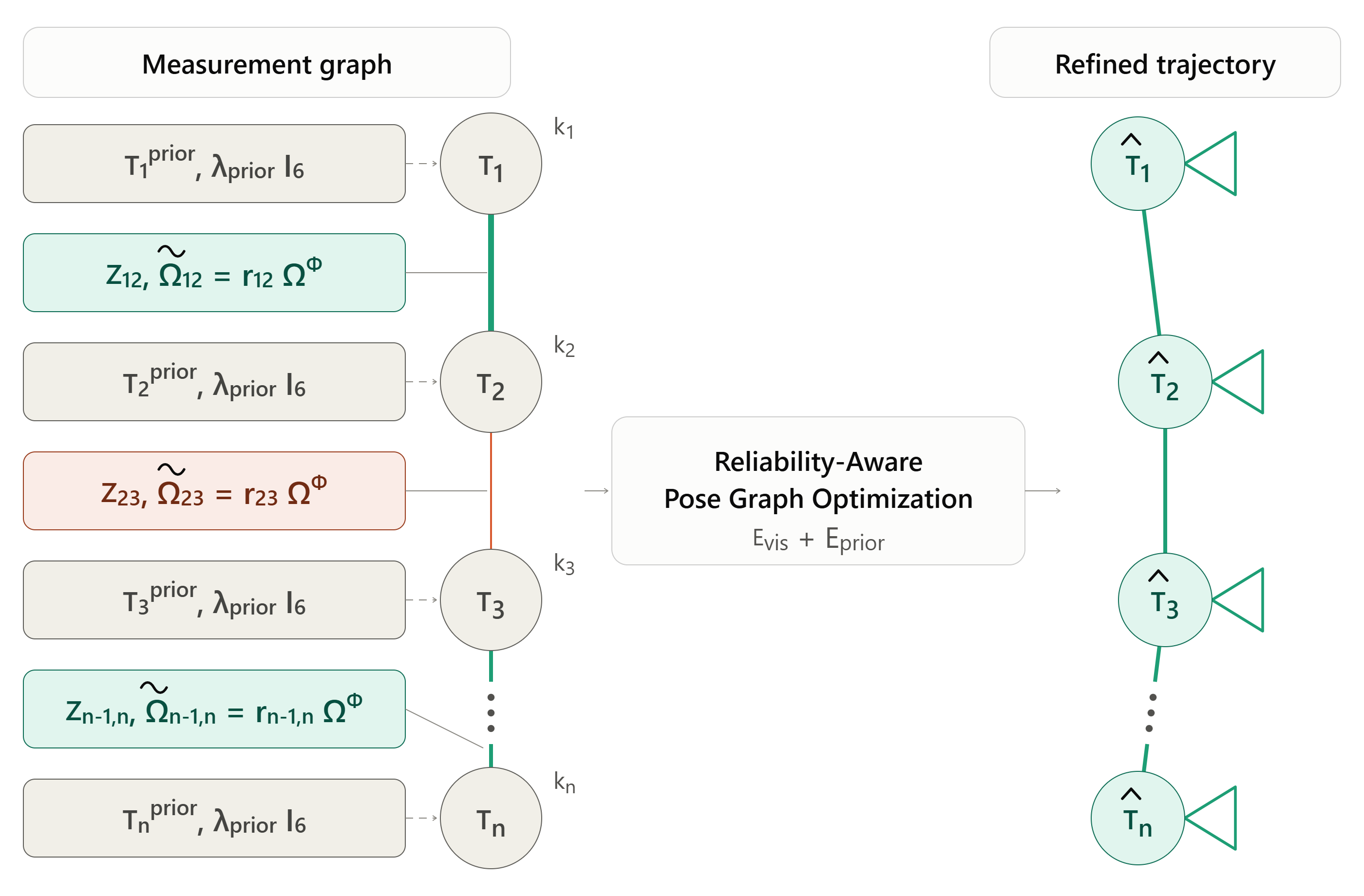}
    \caption{
    Reliability-aware pose-graph optimization in AgroMap3D.
    Each keyframe $k_i$ carries a pose variable
    $\mathbf{T}_i\in SE(3)$ (grey, left). A noisy pose prior
    $\mathbf{T}^{\mathrm{prior}}_i$ enters as a soft unary factor with
    quadratic weight $\lambda_{\mathrm{prior}}\mathbf{I}_6$.
    Consecutive keyframes are linked by relative visual measurements
    $\mathbf{Z}_{ij}$ from the geometric provider $\Phi$, whose base
    information $\mathbf{\Omega}^{\Phi}_{ij}$ is modulated by the combined
    reliability $r_{ij}$; thicker green edges indicate more reliable
    constraints and thinner orange edges indicate down-weighted constraints.
    Minimizing $E_{\mathrm{vis}}+E_{\mathrm{prior}}$ yields the refined poses
    $\hat{\mathbf{T}}_i\equiv\mathbf{T}_{\mathrm{est}}(k_i)$ (teal, right).
    The figure depicts the pose-graph optimization stage; use of the pose
    cue for metric scaling and reliability computation is described in
    Sec.~\ref{sec:proposed_pipeline}.
    }
    \label{fig:PGO}
\end{figure}

\subsection{Dual-Rate Reliability}
\label{subsec:reliability}

Agricultural scenes are only partially rigid: wind-driven vegetation,
thin structures, shadows, and repetitive appearance can make locally
plausible geometric constraints temporally unstable. AgroMap3D therefore
evaluates reliability both on the geometric keyframe pair and at a finer
temporal stride between the two keyframes.

For any evaluated frame pair indexed by $\tau$, we compute a pixel-wise
reliability map
\begin{equation}
\begin{split}
R_\tau(\mathbf{u}) = \operatorname{clip}\bigl(
&\alpha R_{\mathrm{veg},\tau}(\mathbf{u}) \\
&+ (1-\alpha) R_{\mathrm{temp},\tau}(\mathbf{u}),\,0.05,\,1
\bigr),
\end{split}
\label{eq:pixel_reliability}
\end{equation}
where $\mathbf{u}$ denotes a pixel coordinate.
$R_{\mathrm{veg}}$ softly reduces reliability in regions with stronger
HSV-based greenness, while $R_{\mathrm{temp}}$ combines photometric and
optical-flow residuals after approximate camera-motion compensation using
the available pose cue. Larger values denote more reliable observations.
We use fixed weights $\alpha=0.35$ and $1-\alpha=0.65$ across all evaluated
sequences, giving greater weight to temporal consistency. Clipping to
$[0.05,1]$ bounds the score and retains a nonzero reliability floor.
Further implementation details are provided in the supplementary material.

The superscripts $\mathrm{kf}$ and $\mathrm{dr}$ denote the
keyframe-pair and intermediate-frame reliability components, respectively.
For the geometric keyframe pair $(i,j)$, the first scalar reliability is
the spatial mean of its reliability map:
\begin{equation}
r^{\mathrm{kf}}_{ij}
=
\frac{1}{|\Omega_{ij}|}
\sum_{\mathbf{u}\in\Omega_{ij}}
R_{ij}(\mathbf{u}),
\label{eq:kf_reliability}
\end{equation}
where $\Omega_{ij}$ denotes the image-pixel domain.

Let $\mathcal{D}_{ij}$ denote the set of intermediate frame pairs sampled
between neighboring keyframes $i$ and $j$. The denser temporal reliability
is
\begin{equation}
r^{\mathrm{dr}}_{ij}
=
\frac{1}{|\mathcal{D}_{ij}|}
\sum_{\tau\in\mathcal{D}_{ij}}
\frac{1}{|\Omega_{\tau}|}
\sum_{\mathbf{u}\in\Omega_{\tau}}
R_{\tau}(\mathbf{u}),
\label{eq:dense_reliability}
\end{equation}
where $\Omega_\tau$ is the pixel domain of the corresponding intermediate
frame pair. The combined edge reliability is
\begin{equation}
r_{ij}
=
r^{\mathrm{kf}}_{ij}\,
r^{\mathrm{dr}}_{ij}.
\label{eq:edge_reliability}
\end{equation}

Thus, $r^{\mathrm{kf}}_{ij}$ captures the reliability of the geometric
keyframe pair itself, while $r^{\mathrm{dr}}_{ij}$ measures whether that
constraint remains temporally stable across the intervening video stream.
The pixel-wise reliability maps are intentionally summarized into a scalar
because the pose graph operates on relative-pose factors. The intermediate
frames affect only this constraint weighting; they do not introduce
additional geometric edges or map points.

\subsection{Reliability-Aware Global Optimization}
\label{subsec:pose_graph}

We construct a pose graph
$\mathcal{G}=(\mathcal{V},\mathcal{E})$ over the selected keyframes.
For every visual edge $(i,j)\in\mathcal{E}$, the base information from the
geometric provider is modulated by the combined reliability:
\begin{equation}
\widetilde{\mathbf{\Omega}}_{ij}
=
r_{ij}\mathbf{\Omega}^{\Phi}_{ij}.
\label{eq:edge_reweight}
\end{equation}
In the implementation, the resulting rotational and translational diagonal
weights are bounded to avoid degenerate or excessively strong factors;
the resulting matrix is denoted by $\mathbf{\Omega}_{ij}$.

Each visual edge carries the relative measurement $\mathbf{Z}_{ij}$ and
reliability-weighted information $\mathbf{\Omega}_{ij}$. Its residual is
\begin{equation}
\mathbf{e}^{\mathrm{vis}}_{ij}
=
\operatorname{Log}
\left(
\mathbf{Z}_{ij}^{-1}
\mathbf{T}_{i}^{-1}\mathbf{T}_{j}
\right)^{\vee}
\in\mathbb{R}^{6}.
\label{eq:visual_residual}
\end{equation}

When a global pose cue is available, it enters as the soft $SE(3)$ residual
\begin{equation}
\mathbf{e}^{\mathrm{prior}}_{k}
=
\operatorname{Log}
\left(
{\mathbf{T}^{\mathrm{prior}}_{k}}^{-1}
\mathbf{T}_{k}
\right)^{\vee}.
\label{eq:prior_residual}
\end{equation}

The refined trajectory is obtained by
\begin{align}
\{\mathbf{T}_{\mathrm{est}}(k)\}
=
\arg\min_{\{\mathbf{T}_{k}\}}
&
\sum_{(i,j)\in\mathcal{E}}
{\mathbf{e}^{\mathrm{vis}}_{ij}}^{\!\top}
\mathbf{\Omega}_{ij}
\mathbf{e}^{\mathrm{vis}}_{ij}
\nonumber\\
&+
\lambda_{\mathrm{prior}}
\sum_{k\in\mathcal{K}_{\mathrm{prior}}}
\left\|
\mathbf{e}^{\mathrm{prior}}_{k}
\right\|_2^2 ,
\label{eq:pgo}
\end{align}
where $\mathcal{K}_{\mathrm{prior}}\subseteq\mathcal{K}$ is the set of
keyframes that have a pose prior and $\lambda_{\mathrm{prior}}$ controls
the strength of the quadratic pose-prior factor. We denote the visual
term by $E_{\mathrm{vis}}$ and the weighted prior term by
$E_{\mathrm{prior}}$. In the reported configuration,
$\lambda_{\mathrm{prior}}=1$. Equivalently, the prior contributes
$\lambda_{\mathrm{prior}}\mathbf{I}_6$ as its information in the
Gauss--Newton system.

The global cue provides field-scale anchoring, while the
reliability-weighted visual constraints refine local translation and
orientation. With the cue enabled, optimization is initialized from the
cue trajectory, and its poses remain soft optimization constraints.
Without a cue, the prior term is omitted, metric rescaling is disabled,
and temporal reliability uses photometric and optical-flow evidence
without pose-based motion compensation. The trajectory is initialized by
chaining consecutive visual measurements, with a weak anchor on the first
pose to resolve gauge freedom.

Figure~\ref{fig:PGO} summarizes the pose-graph optimization stage.

\subsection{Dense Field Map Assembly}
\label{subsec:dense_fusion}

After optimization, local MASt3R points retained from consecutive
keyframe pairs are transformed using the refined poses. For a point
$\hat{\mathbf{x}}_{C_i}(\mathbf{u})$ associated with keyframe $k_i$,
\begin{equation}
\mathbf{x}_{W}(\mathbf{u})
=
\mathbf{T}_{\mathrm{est}}(k_i)
\hat{\mathbf{x}}_{C_i}(\mathbf{u}).
\label{eq:dense_transform}
\end{equation}

The transformed points retain their RGB attributes and are accumulated
uniformly across the sequence. When the global point budget is exceeded,
the accumulated points are uniformly subsampled to form the final dense
field map $\mathcal{M}$. Reliability therefore affects the map indirectly
through the refined camera trajectory rather than by discarding or
reweighting individual vegetation points. This retains vegetation
observations as map content without explicitly resolving their non-rigid
motion. The same feed-forward geometry supplies both the local pose
constraints and the dense map content; no second geometry network is
required.
\section{Experiments}
\label{sec:experiments}

We evaluate AgroMap3D on agricultural UAV video with three objectives:
(i) quantify how local geometry and reliability weighting complement
an imperfect global pose cue,
(ii) compare trajectory behavior with recent RGB-only SLAM systems
under their respective input configurations, and
(iii) qualitatively examine trajectory consistency and dense-map
assembly. Controlled component and reliability ablations are reported in
Sec.~\ref{sec:ablation}.

\subsection{Experimental Setup}
\label{subsec:experimental_setup}

The evaluation datasets are described in Sec.~\ref{subsec:datasets}.
A sequence-dependent fixed stride bounds the number of geometric
keyframes on longer recordings while retaining denser sampling on
shorter sequences. The reference trajectory $\mathbf{T}_{\mathrm{ref}}$
is used both for trajectory evaluation and to construct synthetically
degraded global pose cues. The clean reference is never supplied
directly to the estimator. Nevertheless, the cue and evaluation
reference share the same source, so this protocol isolates behavior
under controlled pose perturbations and does not independently
establish performance with measured onboard GNSS/IMU cues.

Unless otherwise stated, AgroMap3D uses the released MASt3R ViT-Large
metric model~\cite{leroy2024grounding} with $512$-pixel inference
resolution, consecutive keyframe constraints, and dual-rate reliability
with temporal stride 2. Pose-graph optimization uses 30 iterations and
a quadratic $\mathrm{SE}(3)$ pose-prior factor with
$\lambda_{\mathrm{prior}}=1$. The default degraded cue uses fixed
seed 42 with Gaussian perturbations of $0.1$\,m translational and
$2^\circ$ rotational standard deviation, together with additional
bias and temporally varying drift. The default protocol does not
include pose dropouts or isolated outlier spikes. Complete corruption
parameters and additional cue-quality levels are provided in the
supplementary material.

All methods use the same predefined sequence-specific temporal
windows. Window selection is independent of trajectory accuracy;
dataset-specific inclusion and failure accounting are described below.

\subsection{Evaluation Datasets}
\label{subsec:datasets}

\textbf{AgroMap3D dataset.}
The AgroMap3D collection supports targeted evaluation of
reliability-aware RGB mapping across varied vegetation appearances,
observation ranges, and UAV flight patterns, complementing our
evaluation on the public GrapeSLAM dataset. We collected 22 monocular RGB UAV video sequences for dense 3D agricultural mapping, comprising 15 recorded with DJI Mavic~3 and seven with DJI Mini platforms. The dataset contains $88{,}784$ source frames recorded at $30$\,fps. 19 videos have a resolution of
$1920\times1080$ pixels, and 3 videos have $3840\times2160$ pixels.
The selected evaluation windows total $42.02$\,min, with individual
durations ranging from $13.7$ to $359.3$\,s. For all sequences, the flight heights ranged from $0.6$ to $7.6$\,m and averaged approximately $3.0$\,m. The collection spans 10 scene and flight categories, covering repetitive crop structure,
dry and sparse vegetation, varying observation ranges, long forward
flights, revisits, turn-backs, and orbital motion.

Table~\ref{tab:datasets} summarizes the sequence composition and
selected-window duration per category. Each sequence includes a
trajectory reference extracted from onboard flight logs using AirData,
with RTK-based positioning for Mavic~3 and non-RTK positioning for Mini.
These platform-dependent references are not uniformly treated as
surveyed ground truth.

\noindent\textbf{GrapeSLAM dataset.}
We additionally evaluate on GrapeSLAM~\cite{wang2025grapeslam},
a public vineyard UAV dataset recorded with a DJI Phantom~4 RTK
under varying viewpoints and challenging illumination conditions.
The released collection contains 24 RGB videos with associated
flight logs. Evaluation windows are restricted to valid log coverage,
and aggregate results use the 23 sequences evaluable by all seven
configurations. Per-sequence results, sampling, reference provenance
and processing, synchronization, failure accounting, and method-specific
preprocessing, checkpoints, and keyframe settings are detailed in the
supplementary.

\begin{table}[t]
\centering\footnotesize
\setlength{\tabcolsep}{2pt}
\renewcommand{\arraystretch}{1.2}
\caption{AgroMap3D dataset composition. Dur.: total selected-window
duration per category (min).}
\label{tab:datasets}
\begin{tabular*}{\columnwidth}{@{\extracolsep{\fill}}llccl@{}}
\toprule
Condition & Platform & \# & Dur. & Dominant challenge \\
\midrule
Close/front view & Mavic~3 & 2 & 3.10 & Viewpoint change \\
Dry mixed & Mavic~3 & 1 & 4.93 & Sparse structure \\
Range variation & Mavic~3 & 2 & 4.64 & Scale/viewpoint change \\
Dry close-range & Mavic~3 & 3 & 10.85 & Thin dry vegetation \\
Front-view revisit & Mavic~3 & 1 & 0.97 & Curved revisit \\
Long forward flight & Mavic~3 & 1 & 3.25 & Accumulated drift \\
Turn-back & Mavic~3 & 1 & 1.33 & Abrupt heading change \\
Repeated/small plants & Mavic~3 & 4 & 5.43 & Repetitive structure \\
Perspective/rows & Mini & 3 & 6.43 & Row ambiguity \\
$360^\circ$ orbit & Mini & 4 & 1.10 & Orbital motion \\
\midrule
\textbf{Total} & & \textbf{22} & \textbf{42.02} & \\
\bottomrule
\end{tabular*}
\end{table}
\subsection{Baselines and Comparison Protocol}
\label{subsec:baselines}

We compare AgroMap3D with four RGB-only learned SLAM systems.
DROID-SLAM~\cite{teed2021droid} provides a general learned visual SLAM
baseline, while DROID-W~\cite{li2026droidw} incorporates uncertainty-aware
optimization. MASt3R-SLAM~\cite{murai2025mast3r} uses the same MASt3R
model family as AgroMap3D's local provider within a complete RGB-only
SLAM system. VGGT-SLAM~\cite{maggio2026vggt} provides an alternative
based on feed-forward multi-view geometry.

Tables~\ref{tab:trajectory_summary} and~\ref{tab:grapeslam_summary}
compare the four external SLAM systems, two diagnostic controls,
and full AgroMap3D. The external baselines and the visual-graph-only
control use RGB without a global pose cue. The global-cue-only control
uses no visual refinement, while full AgroMap3D combines RGB with the
same degraded cue. The comparison therefore reflects different inputs
as well as different methods. The visual-graph-only control uses
consecutive keyframe constraints and is not a complete RGB-only SLAM
system. Controlled ablations in Sec.~\ref{sec:ablation} examine the
contributions of local geometry, the global cue, and reliability
weighting. All methods use the same evaluation windows and scoring
procedure within each dataset.

\subsection{Evaluation Metrics}
\label{subsec:evaluation_metrics}

We report absolute trajectory error (ATE), relative translation error
(RPE-T), and mean geodesic rotation error. ATE is the translational
trajectory RMSE after alignment. RPE-T is the translational relative-pose
RMSE over consecutive matched poses. Rotation error is the mean
geodesic difference between aligned estimated and reference camera
orientations.

Estimated and reference poses are associated by exact frame identity
and aligned using the same per-sequence $\mathrm{Sim}(3)$ procedure.
Metrics are computed independently for each sequence, and dataset-level
means weight the evaluated sequences equally. We additionally report
the median per-sequence ATE to reduce sensitivity to large sequence-level
errors. Consecutive matched-pose intervals can differ between methods;
pose coverage, comparisons on common frame identities, and full metric
definitions are provided in the supplementary material.
Because $\mathrm{Sim}(3)$ alignment includes scale correction, these
metrics assess aligned trajectory agreement, not absolute georeferencing
or recovered scale accuracy.

\subsection{Trajectory Accuracy}
\label{subsec:quantitative_results}

Table~\ref{tab:trajectory_summary} reports trajectory accuracy on the
AgroMap3D dataset. Full AgroMap3D achieves $0.219$\,m mean ATE,
$0.207$\,m median ATE, $0.204$\,m mean RPE-T, and $4.98^\circ$
mean rotation error, obtaining the lowest values across the four
reported metrics. Among the external RGB-only systems, DROID-W
achieves the lowest mean ATE at $1.629$\,m. AgroMap3D also obtains
lower ATE than VGGT-SLAM on 21 of the 22 sequences. As described in
Sec.~\ref{subsec:baselines}, input configurations differ, so these
gains cannot be attributed to reliability weighting alone.
Relative to the global-cue-only control, the full system reduces
mean ATE from $0.300$\,m to $0.219$\,m. The contributions of local
visual refinement and reliability weighting are examined separately
in Sec.~\ref{sec:ablation}.

\begin{table}[t]
\centering\footnotesize
\setlength{\tabcolsep}{2pt}
\renewcommand{\arraystretch}{1.2}
\caption{Trajectory accuracy on the AgroMap3D dataset after
per-sequence $\mathrm{Sim}(3)$ alignment. Med.: median ATE.}
\label{tab:trajectory_summary}
\begin{tabular*}{\columnwidth}{@{\extracolsep{\fill}}lcccc@{}}
\toprule
Method & ATE$\downarrow$ [m] & Med.$\downarrow$ [m] & RPE-T$\downarrow$ [m] & Rot.$\downarrow$ [$^\circ$] \\
\midrule
DROID-SLAM\cite{teed2021droid} & 3.920 & 0.699 & 0.396 & 34.2 \\
DROID-W\cite{li2026droidw} & 1.629 & 0.964 & 0.360 & 31.7 \\
MASt3R-SLAM\cite{murai2025mast3r} & 2.213 & 0.817 & 0.693 & 38.1 \\
VGGT-SLAM\cite{maggio2026vggt} & 5.535 & 3.992 & 0.777 & 34.0 \\
\midrule
Visual graph only & 5.795 & 2.689 & 0.385 & 66.4 \\
Global cue only & 0.300 & 0.275 & 0.258 & 6.20 \\
\midrule
\textbf{AgroMap3D} & \textbf{0.219} & \textbf{0.207} & \textbf{0.204} & \textbf{4.98} \\
\bottomrule
\end{tabular*}
\end{table}

\begin{table}[t]
\centering\footnotesize
\setlength{\tabcolsep}{2pt}
\renewcommand{\arraystretch}{1.2}
\caption{Trajectory accuracy on GrapeSLAM~\cite{wang2025grapeslam} (23/24 sequences
evaluable by all configurations), with scoring as in
Table~\ref{tab:trajectory_summary}.}
\label{tab:grapeslam_summary}
\begin{tabular*}{\columnwidth}{@{\extracolsep{\fill}}lcccc@{}}
\toprule
Method & ATE$\downarrow$ [m] & Med.$\downarrow$ [m] & RPE-T$\downarrow$ [m] & Rot.$\downarrow$ [$^\circ$] \\
\midrule
DROID-SLAM\cite{teed2021droid} & 2.339 & 0.367 & 0.137 & 43.2 \\
DROID-W\cite{li2026droidw} & 1.566 & 0.554 & \textbf{0.062} & 42.3 \\
MASt3R-SLAM\cite{murai2025mast3r} & 1.612 & 0.550 & 0.445 & 26.3 \\
VGGT-SLAM\cite{maggio2026vggt} & 3.153 & 0.712 & 0.246 & 36.4 \\
\midrule
Visual graph only & 3.631 & 1.693 & 0.110 & 72.4 \\
Global cue only & 0.198 & 0.174 & 0.254 & 5.50 \\
\midrule
\textbf{AgroMap3D} & \textbf{0.153} & \textbf{0.122} & 0.135 & \textbf{4.40} \\
\bottomrule
\end{tabular*}
\end{table}

Table~\ref{tab:grapeslam_summary} reports the corresponding evaluation
on GrapeSLAM. AgroMap3D achieves $0.153$\,m mean ATE, $0.122$\,m
median ATE, and $4.4^\circ$ mean rotation error, the lowest reported
values for these metrics. Its mean ATE is also lower than the
$0.198$\,m obtained by the global-cue-only control. However, DROID-W
achieves the lowest mean RPE-T at $0.062$\,m, compared with
$0.135$\,m for AgroMap3D. The lower absolute trajectory error
therefore does not imply an advantage in every metric.

\subsection{Qualitative Trajectory Comparison}
\label{subsec:qualitative_results}

Beyond aggregate trajectory metrics, we visualize a challenging
sequence containing repetitive field structure and turn-back motion.
Estimated trajectories and keyframe frustums are rendered with the
reference trajectory using identical visualization settings.
Dense points are intentionally de-emphasized to highlight trajectory
shape, pose continuity, and keyframe orientation.

\begin{figure*}[t]
    \centering

    \begin{subfigure}[t]{0.485\textwidth}
        \centering
        \includegraphics[width=\linewidth]
        {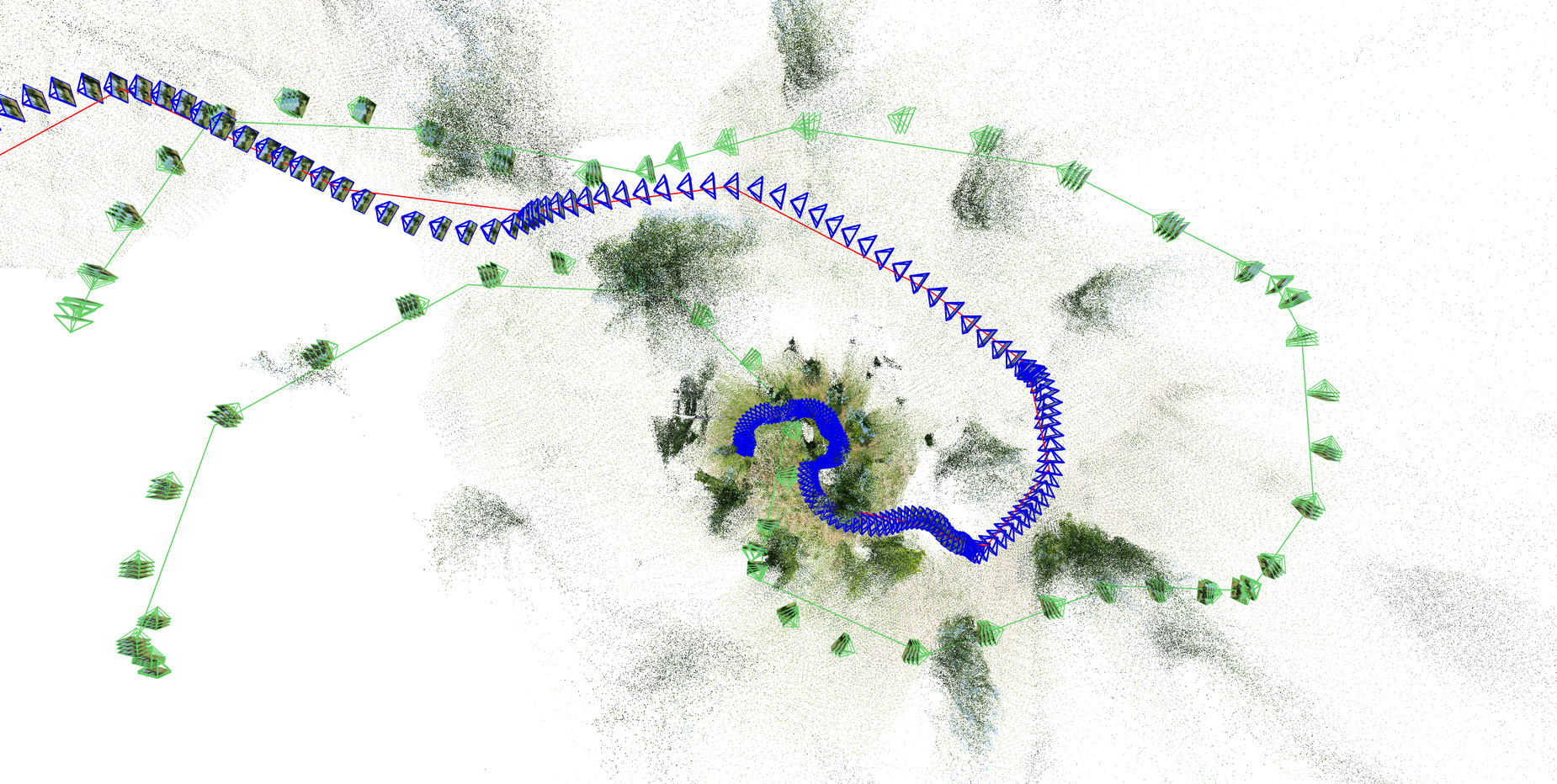}
        \caption{DROID-SLAM}
        \label{fig:qual_droid}
    \end{subfigure}
    \hfill
    \begin{subfigure}[t]{0.485\textwidth}
        \centering
        \includegraphics[width=\linewidth]
        {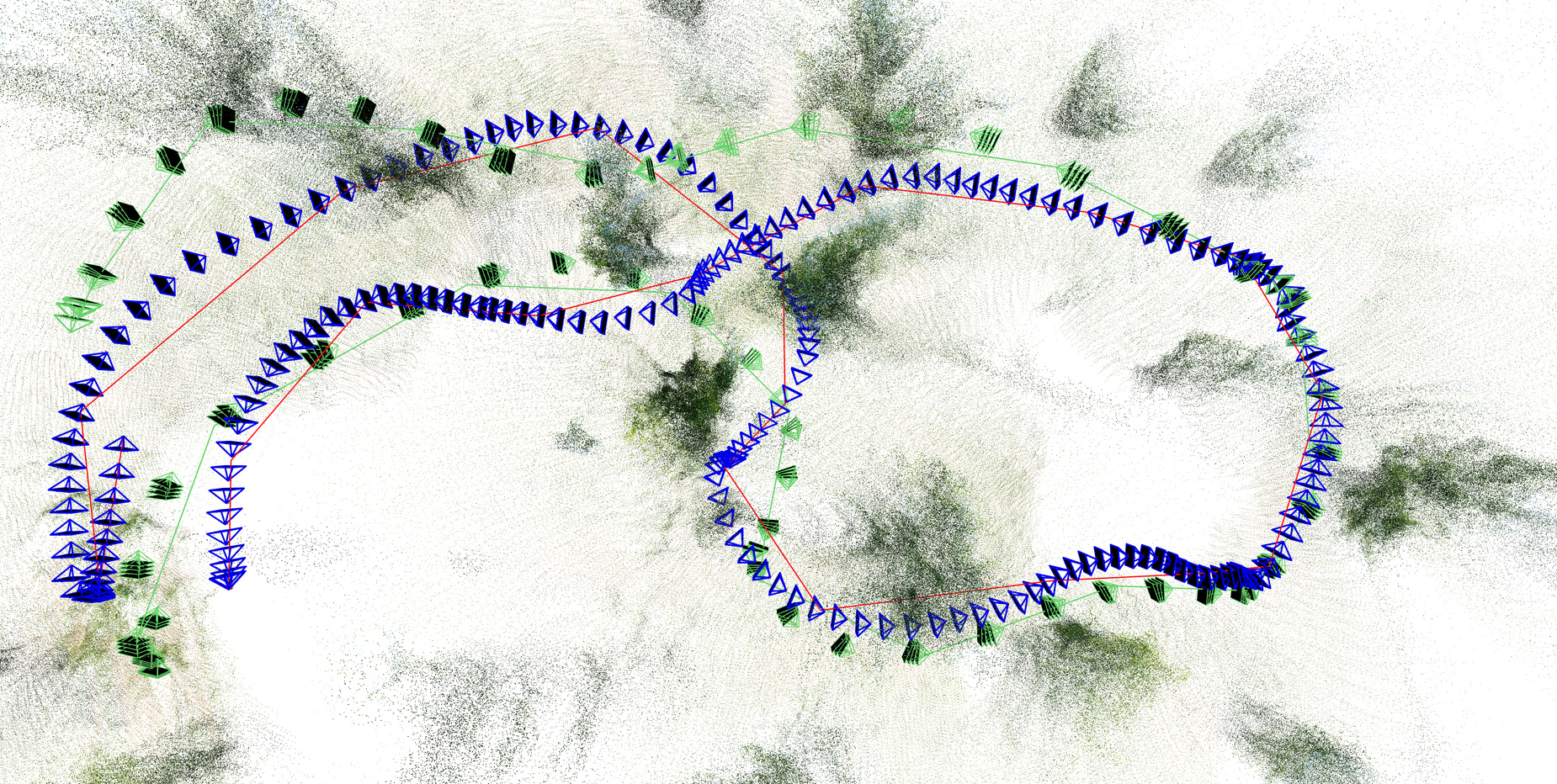}
        \caption{DROID-W}
        \label{fig:qual_droidw}
    \end{subfigure}

    \vspace{1mm}

    \begin{subfigure}[t]{0.485\textwidth}
        \centering
        \includegraphics[width=\linewidth]
        {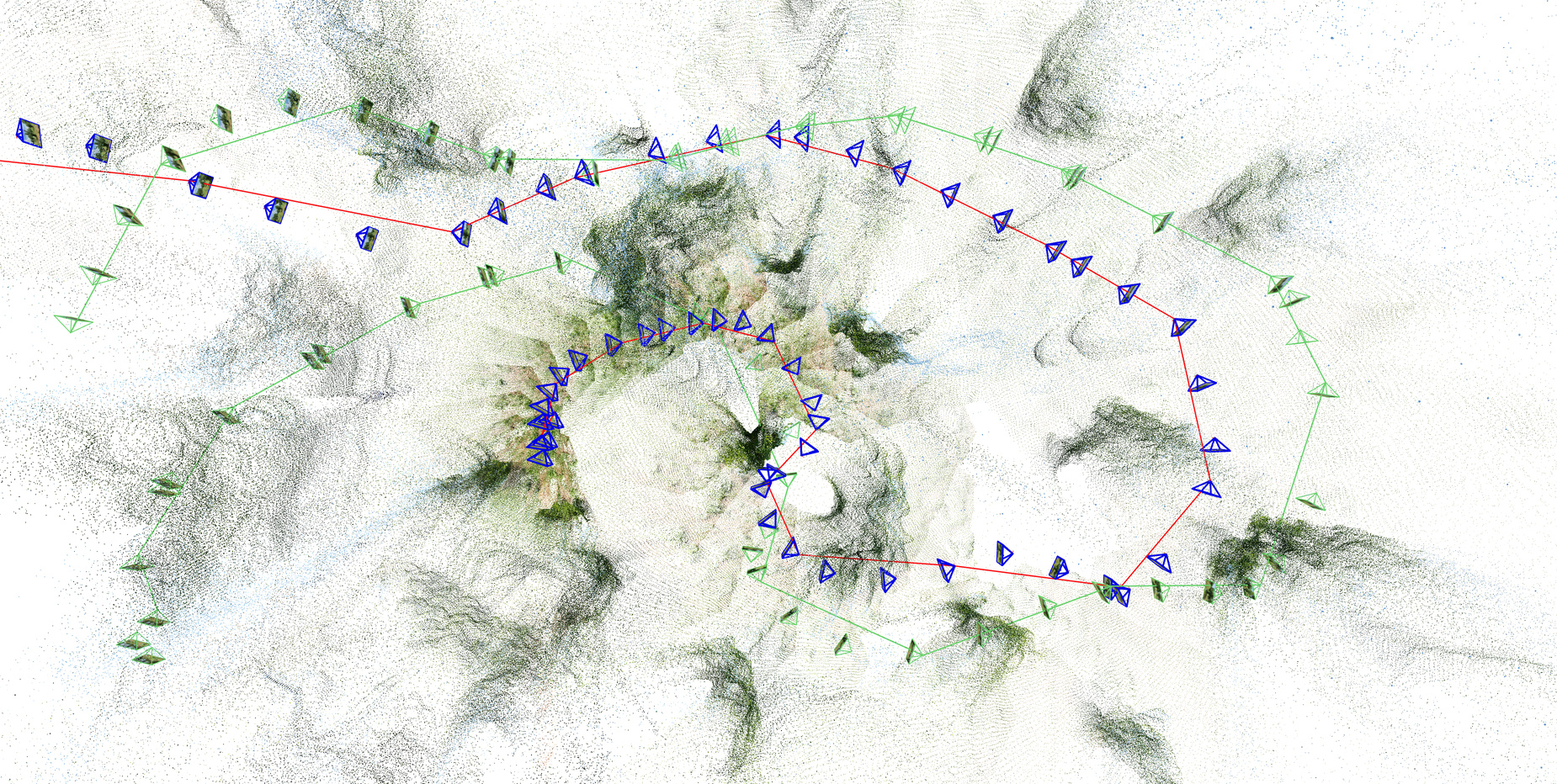}
        \caption{MASt3R-SLAM}
        \label{fig:qual_mast3r}
    \end{subfigure}
    \hfill
    \begin{subfigure}[t]{0.485\textwidth}
        \centering
        \includegraphics[width=\linewidth]
        {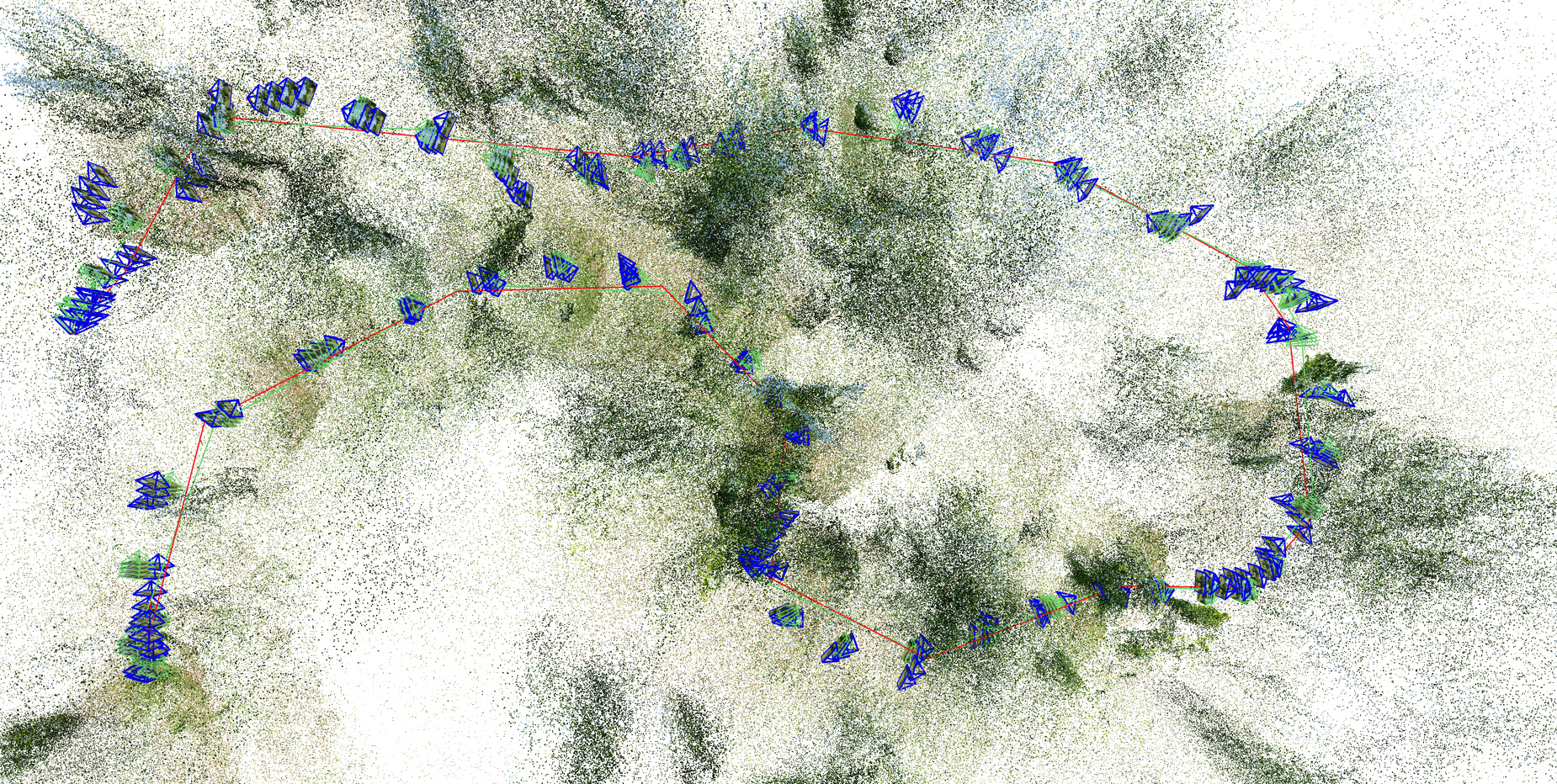}
        \caption{AgroMap3D}
        \label{fig:qual_agromap}
    \end{subfigure}

    \caption{
    Qualitative trajectory comparison on the same challenging agricultural
    UAV sequence with repetitive structure and turn-back motion. In each
    panel, the \textcolor{red}{red trajectory} and \textcolor{blue}{blue
    frustums} indicate the estimated camera poses, while the
    \textcolor{green!50!black}{green trajectory and frustums} indicate the
    reference poses. All methods are rendered under identical visualization
    settings. Dense points are deliberately de-emphasized to highlight
    trajectory shape and pose consistency.
    }
    \label{fig:qualitative_maps}
\end{figure*}

Figure~\ref{fig:qualitative_maps} compares DROID-SLAM, DROID-W,
MASt3R-SLAM, and AgroMap3D on this sequence. AgroMap3D follows the
reference more closely and maintains more coherent keyframe orientations.
As in the quantitative comparison, its configuration includes the
global cue. This example illustrates behavior on one sequence.

For fixed local geometry, translation errors shift pointmaps, while
orientation errors produce displacements that increase with distance
from the camera. Improved poses can therefore support map alignment,
but trajectory metrics do not quantify local surface accuracy.
The supplementary material provides qualitative comparisons of dense
maps assembled from the degraded cue and refined AgroMap3D poses,
with MASt3R geometry held fixed, along with additional reconstructions,
failure cases, and hardware and implementation details.
We do not report comparative runtime or resource-use measurements
and make no claim about relative computational efficiency.

\section{Ablation Studies}
\label{sec:ablation}

We compare reliability weighting and update rate while holding the
geometric provider, keyframes, visual graph topology, optimizer, and
degraded cue fixed. Separate diagnostic controls assess the roles of
visual refinement and cue-dependent processing. All ablations use the
AgroMap3D dataset and scoring protocol from
Sec.~\ref{sec:experiments}.

\begin{table}[t]
\centering\footnotesize
\setlength{\tabcolsep}{1pt}
\renewcommand{\arraystretch}{1.2}
\caption{Component and reliability ablations on the AgroMap3D dataset.
Full AgroMap3D uses dual-rate reliability. Med.: median ATE.}
\label{tab:ablation}
\begin{tabular*}{\columnwidth}{@{\extracolsep{\fill}}lcccc@{}}
\toprule
Configuration & ATE$\downarrow$ [m] & Med.$\downarrow$ [m]
& RPE-T$\downarrow$ [m] & Rot.$\downarrow$ [$^\circ$] \\
\midrule
Visual graph only & 5.795 & 2.689 & 0.385 & 66.4 \\
Global cue only   & 0.300 & 0.275 & 0.258 & 6.20 \\
\midrule
Provider conf. only & 0.254 & 0.247 & 0.215 & 5.25 \\
KF-rate & 0.226 & 0.225 & \textbf{0.201} & \textbf{4.94} \\
\textbf{Full AgroMap3D}
& \textbf{0.219} & \textbf{0.207} & 0.204 & 4.98 \\
\bottomrule
\end{tabular*}
\end{table}

\subsection{Reliability Weighting and Update Rate}
\label{subsec:ablation_reliability}

Table~\ref{tab:ablation} compares three visual-constraint weighting
configurations, all using the same global cue.
Provider confidence only retains the MASt3R-derived base visual-edge
weights $\mathbf{\Omega}^{\Phi}_{ij}$ but disables the proposed
vegetation and temporal reliability terms. kf-rate additionally
modulates each edge using the reliability of its geometric keyframe
pair. Full AgroMap3D uses dual-rate weighting, incorporating
intermediate-frame reliability through
$r_{ij}=r^{\mathrm{KF}}_{ij}r^{\mathrm{DR}}_{ij}$, as defined in
Sec.~\ref{subsec:reliability}. These intermediate frames affect
constraint weighting without adding geometric edges, map points,
or MASt3R forward passes.

kf-rate reduces mean ATE from $0.254$\,m with provider confidence
only to $0.226$\,m. Dual-rate further reduces it to $0.219$\,m
and lowers median per-sequence ATE from $0.225$\,m to $0.207$\,m
relative to kf-rate. The improvement does not extend to every metric:
kf-rate yields slightly lower RPE-T ($0.201$\,m versus $0.204$\,m)
and mean rotation error ($4.94^\circ$ versus $4.98^\circ$).

These experiments assess the combined weighting scheme, but do not
independently isolate the vegetation and temporal terms or distinguish
edge-specific reliability benefits from those of reducing overall
visual influence relative to the prior.

\subsection{Contribution of Visual and Global Cues}
\label{subsec:ablation_prior}

Table~\ref{tab:ablation} also compares visual-graph-only and
global-cue-only diagnostic controls. The visual-graph-only control
removes the global cue and its associated metric rescaling and
approximate camera-motion compensation, and initializes poses by
chaining visual measurements. This cue-removal comparison therefore
changes several components together. The global-cue-only control
contains no visual refinement. All cue-containing variants use the
same degraded cue.

The visual graph alone exhibits substantial accumulated drift,
while the global-cue-only control provides stronger field-scale
anchoring. Adding local visual refinement with provider confidence
reduces mean ATE from $0.300$\,m to $0.254$\,m, RPE-T from
$0.258$\,m to $0.215$\,m, and mean rotation error from
$6.2^\circ$ to $5.25^\circ$. With the same geometry and cue,
dual-rate reliability further reduces mean ATE to $0.219$\,m.
Improvement over the cue-only control therefore combines local
visual refinement and reliability weighting; the reliability-specific
contribution is assessed against the provider-confidence-only setting.

These aggregate gains do not imply improvement over the cue alone
on every sequence. The supplementary material examines cue-quality
sensitivity and qualitatively compares dense maps assembled from
the degraded cue and the refined poses.
\section{Limitations}
\label{sec:limit}
Recent work has addressed 3D ground-truth generation in agriculture,
primarily in controlled or semi-controlled
settings~\cite{ku2025sc,zhang2025wheat3dgs}. Dense foliage, occlusion,
and vegetation motion complicate reference acquisition in field
conditions. Our dense-map comparisons assess alignment and coherence
qualitatively; quantitative surface-accuracy benchmarking requires
an independent dense geometric reference. 

AgroMap3D requires sufficient visual overlap and usable local geometry.
Its consecutive-keyframe graph lacks explicit loop closures and remains
susceptible to drift without a global cue. Synthetic cues are derived
from the evaluation references, whose accuracy varies across platforms;
validation with independently measured onboard cues remains necessary.
The vegetation and temporal reliability terms are not separately
ablated, and edge-specific weighting is not compared with a uniform
reduction of visual weights. Comparative runtime and resource use
are not reported.

\section{Conclusions}
\label{sec:cncl}
We presented \textbf{AgroMap3D}, a reliability-aware dense mapping
framework for agricultural UAV video that combines local feed-forward
geometry with an optional uncertain global pose cue. Its dual-rate
mechanism uses keyframe and intermediate-frame evidence to reweight
visual constraints while retaining vegetation geometry for reconstruction.

Under the synthetic-cue protocol, controlled ablations on the
AgroMap3D dataset show that reliability weighting reduces mean ATE
from $0.254$\,m with provider confidence alone to $0.219$\,m.
The global cue provides field-scale anchoring, while local geometry
and reliability weighting contribute further trajectory refinement.
Complementary evaluation on the public GrapeSLAM
dataset yields $0.153$\,m mean ATE.
With local geometry held fixed, qualitative dense-map comparisons
illustrate improved pointmap alignment and field-scale coherence.

Future work includes validation against independent navigation and
dense geometric references in controlled field plots, separate tests
of vegetation and temporal reliability, runtime and resource
measurements, and extensions for long-range consistency.

\newpage
\small
\bibliographystyle{ieeenat_fullname}
\bibliography{main}

@String(CVPR= {IEEE Conf. Comput. Vis. Pattern Recog.})

@String(ECCV= {Eur. Conf. Comput. Vis.})

@String(ICLR = {Int. Conf. Learn. Represent.})

@String(CVPRW= {IEEE Conf. Comput. Vis. Pattern Recog. Worksh.})

@String(CVPR  = {CVPR})

@String(ECCV  = {ECCV})

@String(ICLR  = {ICLR})

@String(CVPRW= {CVPRW})

@inproceedings{ku2025sc,
  title={Sc-nerf: Nerf-based point cloud reconstruction using a stationary camera for agricultural applications},
  author={Ku, Kibon and Jubery, Talukder Z and Rodriguez, Elijah and Balu, Aditya and Sarkar, Soumik and Krishnamurthy, Adarsh and Ganapathysubramanian, Baskar},
  booktitle={ CVPRW},
  pages={5472--5481},
  year={2025}}

@inproceedings{zhang2025wheat3dgs,
  title={Wheat3dgs: In-field 3d reconstruction, instance segmentation and phenotyping of wheat heads with gaussian splatting},
  author={Zhang, Daiwei and Gajardo, Joaquin and Medic, Tomislav and Katircioglu, Isinsu and Boss, Mike and Kirchgessner, Norbert and Walter, Achim and Roth, Lukas},
  booktitle={ CVPRW},
  pages={5360--5370},
  year={2025} }

@article{campos2021orb,
  title={Orb-slam3: An accurate open-source library for visual, visual--inertial, and multimap slam},
  author={Campos, Carlos and Elvira, Richard and Rodr{\'\i}guez, Juan J G{\'o}mez and Montiel, Jos{\'e} MM and Tard{\'o}s, Juan D},
  journal={IEEE Trans. Robot.},

  year={2021}
}

@inproceedings{schonberger2016structure,
  title={Structure-from-motion revisited},
  author={Sch{\"o}nberger, Johannes L and Frahm, Jan-Michael},
  booktitle={CVPR},
  year={2016}
}

@inproceedings{pan2024global,
  title={Global structure-from-motion revisited},
  author={Pan, Linfei and Bar{\'a}th, D{\'a}niel and Pollefeys, Marc and Sch{\"o}nberger, Johannes L},
  booktitle={ECCV},
  year={2024}
}

@article{teed2021droid,
  title={Droid-slam: Deep visual slam for monocular, stereo, and rgb-d cameras},
  author={Teed, Zachary and Deng, Jia},
  journal={NeurIPS},
  year={2021}
}

@article{teed2023deep,
  title={Deep patch visual odometry},
  author={Teed, Zachary and Lipson, Lahav and Deng, Jia},
  journal={NeurIPS},
  year={2023}
}

@inproceedings{wang2024dust3r,
  title={Dust3r: Geometric 3d vision made easy},
  author={Wang, Shuzhe and Leroy, Vincent and Cabon, Yohann and Chidlovskii, Boris and Revaud, Jerome},
  booktitle={CVPR},
  year={2024}
}

@inproceedings{leroy2024grounding,
  title={Grounding image matching in 3d with mast3r},
  author={Leroy, Vincent and Cabon, Yohann and Revaud, J{\'e}r{\^o}me},
  booktitle={ECCV},
  year={2024},
}

@inproceedings{cabon2025must3r,
  title={Must3r: Multi-view network for stereo 3d reconstruction},
  author={Cabon, Yohann and Stoffl, Lucas and Antsfeld, Leonid and Csurka, Gabriela and Chidlovskii, Boris and Revaud, Jerome and Leroy, Vincent},
  booktitle={CVPR},
  year={2025}
}

@inproceedings{wang2025vggt,
  title={Vggt: Visual geometry grounded transformer},
  author={Wang, Jianyuan and Chen, Minghao and Karaev, Nikita and Vedaldi, Andrea and Rupprecht, Christian and Novotny, David},
  booktitle={CVPR},
  year={2025}
}

@inproceedings{yang2025fast3r,
  title={Fast3r: Towards 3d reconstruction of 1000+ images in one forward pass},
  author={Yang, Jianing and Sax, Alexander and Liang, Kevin J and Henaff, Mikael and Tang, Hao and Cao, Ang and Chai, Joyce and Meier, Franziska and Feiszli, Matt},
  booktitle={CVPR},
  year={2025}
}

@inproceedings{jang2025pow3r,
  title={Pow3r: Empowering unconstrained 3d reconstruction with camera and scene priors},
  author={Jang, Wonbong and Weinzaepfel, Philippe and Leroy, Vincent and Agapito, Lourdes and Revaud, Jerome},
  booktitle={CVPR},
  year={2025}
}

@inproceedings{duisterhof2025mast3r,
  title={Mast3r-sfm: a fully-integrated solution for unconstrained structure-from-motion},
  author={Duisterhof, Bardienus Pieter and Zust, Lojze and Weinzaepfel, Philippe and Leroy, Vincent and Cabon, Yohann and Revaud, Jerome},
  booktitle={3DV},
  year={2025}
}

@inproceedings{murai2025mast3r,
  title={Mast3r-slam: Real-time dense slam with 3d reconstruction priors},
  author={Murai, Riku and Dexheimer, Eric and Davison, Andrew J},
  booktitle={CVPR},
  year={2025}
}

@article{maggio2026vggt,
  title={Vggt-slam: Dense rgb slam optimized on the sl (4) manifold},
  author={Maggio, Dominic and Lim, Hyungtae and Carlone, Luca},
  journal={NeurIPS},
  year={2026}
}

@article{deng2025vggt,
  title={VGGT-Long: Chunk it, Loop it, Align it--Pushing VGGT's Limits on Kilometer-scale Long RGB Sequences},
  author={Deng, Kai and Ti, Zexin and Xu, Jiawei and Yang, Jian and Xie, Jin},
  journal={arXiv preprint arXiv:2507.16443},
  year={2025}
}

@article{antsfeld2026s,
  title={S-MUSt3R: Sliding Multi-view 3D Reconstruction},
  author={Antsfeld, Leonid and Chidlovskii, Boris and Cabon, Yohann and Leroy, Vincent and Revaud, Jerome},
  journal={arXiv preprint arXiv:2602.04517},
  year={2026}
}

@article{xu2026r,
  title={{R}$^3$: 3D Reconstruction via Relative Regression},
  author={Xu, Congrong and Gao, Huachen and Chen, Xingyu and Xiu, Yuliang and Gao, Jun and Chen, Anpei},
  journal={arXiv preprint arXiv:2605.26519},
  year={2026}
}

@inproceedings{wang2025continuous,
  title={Continuous 3d perception model with persistent state},
  author={Wang, Qianqian and Zhang, Yifei and Holynski, Aleksander and Efros, Alexei A and Kanazawa, Angjoo},
  booktitle={CVPR},
  year={2025}
}

@article{wu2026point3r,
  title={Point3r: Streaming 3d reconstruction with explicit spatial pointer memory},
  author={Wu, Yuqi and Zheng, Wenzhao and Zhou, Jie and Lu, Jiwen},
  journal={ NeurIPS},

  year={2026}
}

@article{bescos2018dynaslam,
  title={DynaSLAM: Tracking, mapping, and inpainting in dynamic scenes},
  author={Bescos, Berta and F{\'a}cil, Jos{\'e} M and Civera, Javier and Neira, Jos{\'e}},
  journal={IEEE Robot. Autom. Lett.},
 
  year={2018}
}

@inproceedings{zhang2025monst3r,
  title={Monst3r: A simple approach for estimating geometry in the presence of motion},
  author={Zhang, Junyi and Herrmann, Charles and Hur, Junhwa and Jampani, Varun and Cole, Forrester and Sun, Deqing and Yang, Ming-Hsuan and others},
  booktitle={ICLR},
  year={2025}
}

@article{huang2025vipe,
  title={Vipe: Video pose engine for 3d geometric perception},
  author={Huang, Jiahui and Zhou, Qunjie and Rabeti, Hesam and Korovko, Aleksandr and Ling, Huan and Ren, Xuanchi and Shen, Tianchang and Gao, Jun and Slepichev, Dmitry and Lin, Chen-Hsuan and others},
  journal={arXiv preprint arXiv:2508.10934},
  year={2025}
}

@inproceedings{li2026droidw,
  author    = {Li, Moyang and Zhu, Zihan and Pollefeys, Marc and Barath, Daniel},
  title     = {DROID-SLAM in the Wild},
  booktitle = {CVPR},
  year      = {2026}
}

@article{wang2025grapeslam,
  title={GrapeSLAM: UAV-based monocular visual dataset for SLAM with flight trajectories},
  author={Wang, Kaiwen and V{\'e}lez Mart{\'\i}n, Sergio and Kooistra, Lammert and Wensheng, Wang and Valente, Jo{\~a}o},
  journal={GrapeSLAM: UAV-based monocular visual dataset for SLAM with flight trajectories},
  year={2025},
  publisher={Zenodo}
}

@article{zhan2025agrilira4d,
  title={AgriLiRa4D: A Multi-Sensor UAV Dataset for Robust SLAM in Challenging Agricultural Fields},
  author={Zhan, Zhihao and Ming, Yuhang and Li, Shaobin and Yuan, Jie},
  journal={arXiv preprint arXiv:2512.01753},
  year={2025}
}

@article{pire2019rosario,
  title={The Rosario dataset: Multisensor data for localization and mapping in agricultural environments},
  author={Pire, Taih{\'u} and Mujica, Mart{\'\i}n and Civera, Javier and Kofman, Ernesto},
  journal={IJRR},
  year={2019}
}

@article{cuaran2024under,
  title={Under-canopy dataset for advancing simultaneous localization and mapping in agricultural robotics},
  author={Cuaran, Jose and Baquero Velasquez, Andres Eduardo and Valverde Gasparino, Mateus and Uppalapati, Naveen Kumar and Sivakumar, Arun Narenthiran and Wasserman, Justin and Huzaifa, Muhammad and Adve, Sarita and Chowdhary, Girish},
  journal={IJRR},
  year={2024}
}

\end{document}